\documentclass{article}

\usepackage[preprint]{neurips}

\usepackage[utf8]{inputenc} % allow utf-8 input
\usepackage[T1]{fontenc}    % use 8-bit T1 fonts
\usepackage{hyperref}       % hyperlinks
\usepackage{url}            % simple URL typesetting
\usepackage{booktabs}       % professional-quality tables
\usepackage{amsfonts}       % blackboard math symbols
\usepackage{nicefrac}       % compact symbols for 1/2, etc.
\usepackage{microtype}      % microtypography
\usepackage{xcolor}         % colors

\usepackage{graphicx} 
\usepackage{pifont}
\newcommand{\cmark}{\ding{51}}%
\newcommand{\xmark}{\ding{55}}%

\def\ie{{\em i.e.}}
\def\eg{{\em e.g.}}

\usepackage{tablefootnote}
\newcommand{\tabincell}[2]{\begin{tabular}{@{}#1@{}}#2\end{tabular}}

\usepackage{wrapfig}
\usepackage{makecell}
\usepackage{amsthm,amsmath,amssymb}

\usepackage{mathrsfs}

\usepackage{arydshln} %负责画虚线的包

\usepackage{booktabs}

\usepackage{multirow}
\usepackage{subfig}
\usepackage{caption}

\makeatletter

\newcommand{\Rmnum}[1]{\expandafter\@slowromancap\romannumeral #1@}
\makeatother

\newcommand{\myPara}[1]{\vspace{-0.1cm}\noindent\textbf{#1}}

\usepackage{amsfonts}

\usepackage{caption}
 \usepackage{threeparttable}
\usepackage{tabularx}
\usepackage{longtable}
\usepackage{lipsum}
\usepackage{supertabular}

\usepackage{algorithm}
\usepackage{algorithmic}
\usepackage{caption}
\title{Unaligned RGBT UAV-Anti-UAV Tracking: A Benchmark}

\author{%
Chunhui Zhang$^{1}$, Zhilong Zhang$^{1}$\thanks{Corresponding authors: Zhilong Zhang and Yong Wang}, Chengwei Li$^{2}$, Xiaoyang Lin$^{2}$, Jiajun Zhu$^{2}$, \\
\textbf{Dawei Lu$^{1}$, Yong Wang$^{2*}$, 
Hongqi Fan$^{1}$} \\
  $^{1}$ National University of Defense Technology, Changsha, 410073, China\\
  $^{2}$ School of Aeronautics and Astronautics, Sun Yat-sen
University, Shenzhen, 518107, China\\
}

\begin{document}

\maketitle

\begin{abstract}

Tracking adversarial unmanned aerial vehicles (UAVs) from a moving pursuer UAV is critical for low-altitude security, yet existing benchmarks are largely restricted to single-modality RGB inputs or assume perfectly aligned multi-modal sensors. In real-world aerial deployment, relying solely on RGB fails under adverse lighting such as night and strong glare, while independent dual-sensor systems inevitably produce spatially misaligned RGB and thermal infrared (TIR) streams due to heterogeneous resolutions, field-of-view discrepancies, and dynamic parallax. To bridge this gap, we introduce \emph{U3-RGBT}, a benchmark dedicated to unaligned RGBT air-to-air tracking. Captured by two dual-sensor UAV platforms (DJI Matrice 30T and DJI Matrice 4TD) without manual pre-alignment, U3-RGBT comprises 210 paired RGB-TIR video sequences totaling 282 K frames across diverse backgrounds, the full diurnal cycle, and complex evasive maneuvers. Each sequence is annotated with axis-aligned bounding boxes, natural language prompts, and 15 tracking attributes. We further evaluate 60 representative trackers spanning visual-based, vision-language, RGBT-based, RGB-X, and SAM-based paradigms, revealing substantial performance bottlenecks under dual-dynamic motion and cross-modal misalignment. The complete dataset, along with codes and tracking results, will be publicly accessible at \href{https://github.com/983632847/Awesome-Multimodal-Object-Tracking}{\color{magenta}{here}}.

\end{abstract}

\section{Introduction}
\label{sec:introduction}

The widespread usage of unmanned aerial vehicles (UAVs) in civil applications, such as precision agriculture, logistics, and infrastructure inspection, has also raised serious security concerns due to unauthorized flights in restricted airspaces~\cite{zhu2020vision,zhang2022webuav,mueller2016benchmark,du2018unmanned,zhang2024awesome}. As a result, Anti-UAV perception systems have attracted growing attention, with visual tracking playing a key role in continuous target localization and trajectory estimation~\cite{jiang2021anti,huang2023anti,xu2025tri,zhao2022vision,javed2022visual}. Earlier aerial benchmarks, including UAV123~\cite{mueller2016benchmark}, UAV20L~\cite{mueller2016benchmark}, DTB70~\cite{li2017visual}, UAVDT~\cite{du2018unmanned}, VisDrone~\cite{zhu2020vision}, UAVDark135~\cite{li2021all}, and WebUAV-3M~\cite{zhang2022webuav}, mainly focus on UAV-to-ground scenarios, where an airborne camera tracks ground objects. More recent Anti-UAV datasets, such as Anti-UAV318~\cite{jiang2021anti}, DUT Anti-UAV~\cite{zhao2022vision}, Anti-UAV600~\cite{zhu2023evidential}, Anti-UAV410~\cite{huang2023anti}, and MM-UAV~\cite{xu2025tri}, turn to ground-to-air views to observe flying UAVs. However, since their cameras are fixed or have limited motion, these datasets cannot reflect the intense relative motion, rapid viewpoint changes, and high-speed pursuit observed in recently emerging, urgent real-world aerial interception scenarios.

Recently, air-to-air tracking benchmarks~\cite{wang2022uav,luo2026a2a,jiang2026ae,kang2026ata} have begun to investigate dynamic pursuit scenarios where a chasing UAV tracks a target UAV. Although UAV-Anti-UAV~\cite{zhang2025far}, the largest air-to-air anti-UAV dataset to date, establishes a crucial foundation for dual-dynamic tracking, it remains constrained to the visible-light (RGB) modality. In real-world low-altitude security operations, relying solely on RGB sensors leads to severe performance degradation under adverse illumination conditions, such as dusk, night, strong glare, and overexposure, or when tiny target UAVs blend into cluttered backgrounds like forests, farmlands, and dense buildings. Incorporating thermal infrared (TIR) cues alongside RGB offers strong complementary information, making multi-modal RGBT tracking a promising solution for all-day, all-weather aerial interception.

However, deploying RGBT tracking on real-world multi-sensor UAV platforms introduces a critical yet largely overlooked challenge: cross-modal spatial misalignment. Mainstream RGBT datasets~\cite{li2019rgb,li2021lasher,zhang2022visible} are typically captured using independent sensor systems, where installation offsets, heterogeneous spatial resolutions, and field-of-view (FoV) discrepancies inevitably cause raw cross-modal images to be misaligned. To simplify algorithm development, existing benchmarks usually undergo costly manual alignment preprocessing, leading most current RGBT trackers~\cite{wu2026utptrack,Lu2025AFTER,cao2024BAT,CAFormer,hui2023bridging} to assume perfect pixel-level correspondence between modalities. While fixed calibration can partially compensate for static sensor offsets, cross-modal correspondences change dynamically as both the pursuer UAV and the target UAV move rapidly in 3D space. In air-to-air tracking, this parallax-induced misalignment is further exacerbated by abrupt camera rotations, drastic scale variations, and heterogeneous sensor configurations across dual-sensor platforms. Consequently, models trained and evaluated solely on pre-aligned data struggle to generalize to raw, unaligned multi-modal inputs in realistic aerial systems~\cite{xiao2026unaligned,jin2026progressive}.

\begin{figure*}[t]
  \centering
  \includegraphics[width=1.0\linewidth]{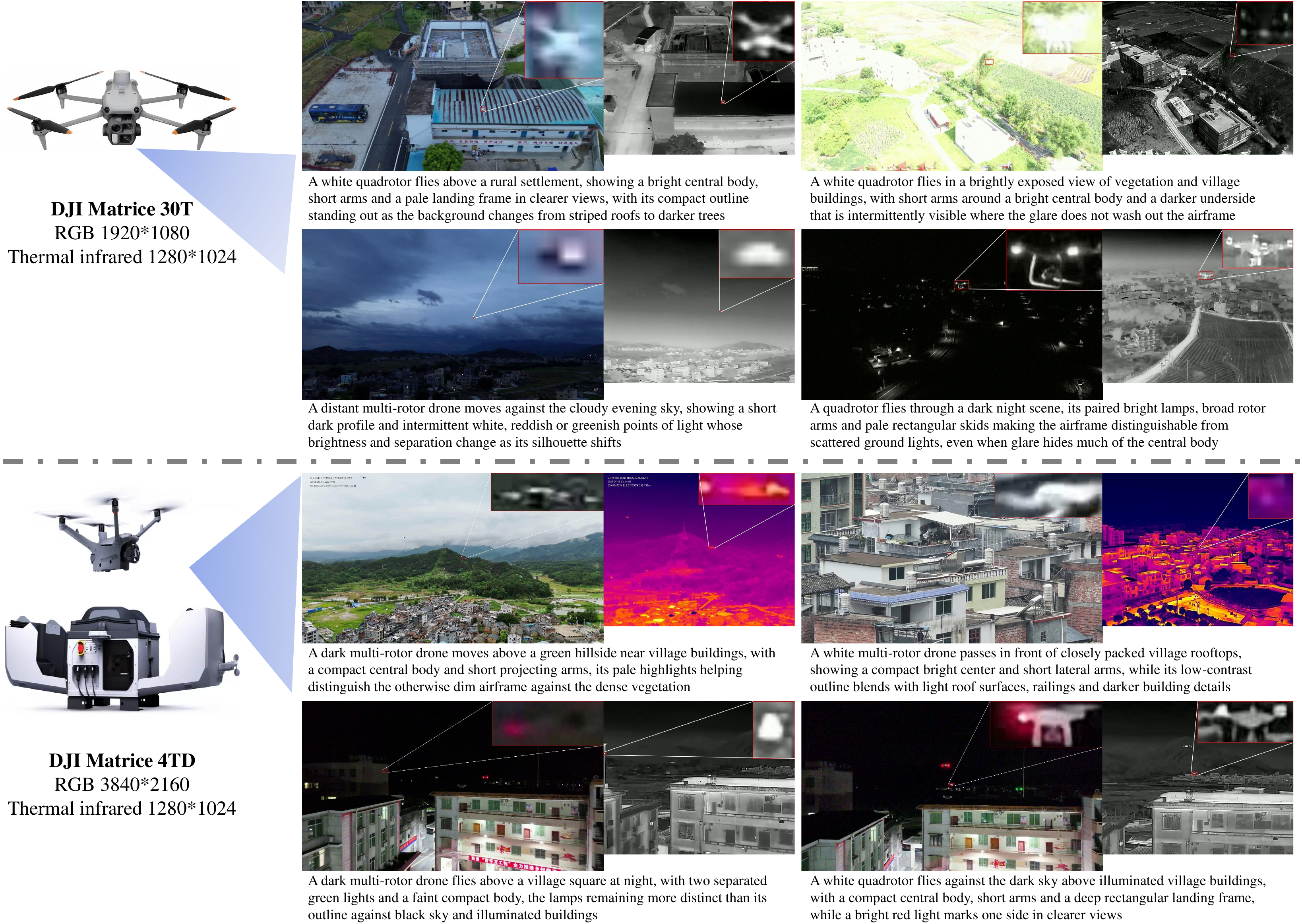}
  \caption{A glance of some video sequences and annotations from the U3-RGBT dataset. Our dataset is collected using two dual-sensor aerial platforms (\ie, DJI Matrice 30T and DJI Matrice 4TD).}
  \label{fig:examples}  
\end{figure*}

To bridge these critical gaps between academic assumptions and real-world aerial deployment, we construct a new benchmark dataset termed U3-RGBT (Unaligned UAV-to-UAV RGBT), specifically tailored for air-to-air unaligned RGBT tracking. Unlike previous ground-based Anti-UAV benchmarks or single-modality air-to-air datasets such as UAV-Anti-UAV~\cite{zhang2025far}, U3-RGBT captures real-world dual-dynamic aerial pursuit using two heterogeneous dual-sensor UAV platforms (\ie, DJI Matrice 30T and DJI Matrice 4TD, see Fig.~\ref{fig:examples}) with strict temporal synchronization but without any manual spatial pre-alignment. This configuration naturally preserves substantial cross-modal discrepancies in resolution ($1920\times1080$ and $3840\times2160$ RGB paired with $1280\times1024$ TIR), field of view, and dynamic parallax. As shown in Tab.~\ref{tab:Comp_U3RGBT}, U3-RGBT comprises 210 paired RGB and TIR video sequences amounting to 282 K frames, covering complex environments (forests, farmlands, villages, and buildings), the full diurnal cycle (daytime, dusk, and night), strong glare, tiny high-speed targets, and multi-UAV distractors. Each sequence is meticulously annotated with axis-aligned bounding boxes, natural language prompts generated by ChatGPT Plus 6.1 Sol with human verification, and 15 fine-grained tracking attributes. Furthermore, we conduct a comprehensive evaluation of 60 representative trackers spanning visual-based, vision-language, RGBT-based, RGB-X and SAM-based paradigms on U3-RGBT, revealing the severe performance bottlenecks of existing methods when facing dual-dynamic motion and unaligned multi-modal inputs.

In summary, our main contributions are threefold:
\begin{itemize}
\item We extend air-to-air adversarial Anti-UAV tracking from single-modality RGB to multi-modal RGBT and explicitly introduce the realistic challenge of unaligned cross-modal inputs under dual-dynamic aerial motion.

\item We construct the U3-RGBT benchmark, consisting of 210 unaligned RGBT video sequences (282 K frames) captured by heterogeneous dual-sensor UAV platforms across diverse environments and the full diurnal cycle, annotated with bounding boxes, verified language prompts, and 15 tracking attributes.

\item We extensively benchmark 60 modern trackers across multiple paradigms on U3-RGBT, providing in-depth diagnostic analyses on cross-modal misalignment and challenging attributes to facilitate future research in practical low-altitude security systems.
\end{itemize}

\begin{table*}[t]
\centering
\scriptsize
%\footnotesize
\renewcommand\arraystretch{1.0}
\caption{Comparison of our U3-RGBT with existing UAV tracking and Anti-UAV tracking datasets.}
	\label{tab:Comp_U3RGBT}
		\setlength{\tabcolsep}{1.1mm}{
			\scalebox{1.0}{
			\begin{tabular}{lcccccccccccccc}
				\Xhline{0.75pt} % 表格横线加粗
				Dataset & Year &  Videos  & Attributes  &   \tabincell{c}{ Min \\ frame} & \tabincell{c}{Mean\\ frame} & \tabincell{c}{Max\\frame} & \tabincell{c}{Total\\ frames}  & \tabincell{c}{ Language \\prompt} 
                 & \tabincell{c}{Misaligned\\data}  &   Sensors  & \tabincell{c}{Air-to-Air} \\
				
				\hline
    
	        	\textbf{UAV123}~\cite{mueller2016benchmark} &  2016 & 123  & 12 & 109  & 915  & 3,085 & 113 K   & \xmark & \xmark  & RGB  & \xmark \\	
                
                \textbf{UAV20L}~\cite{mueller2016benchmark} &  2016 & 20  & 12 & 1,717 & 2,934 & 5,527 & 59 K  & \xmark & \xmark & RGB   & \xmark \\	

                \textbf{DTB70}~\cite{li2017visual} &  2017 & 70  & 11 & 68 & 225 & 699 & 15.8 K    & \xmark & \xmark & RGB  & \xmark  \\	
                
                \textbf{UAVDT}~\cite{du2018unmanned} &  2018 & 50  &  8  & 82 & 742 & 2,969  & 37.1 K   & \xmark   & \xmark & RGB  & \xmark  \\

                \textbf{VisDrone}~\cite{zhu2020vision} &  2021 & 167  & 12 & 90 & 834 & 4,280 & 139.28 K     & \xmark & \xmark & RGB  & \xmark \\
                
                \textbf{UAVDark135}~\cite{li2021all} &  2022 & 135  & 12 & 216 & 929 & 4,571  &  125.47 K    & \xmark & \xmark  & RGB   & \xmark \\

                \textbf{WebUAV-3M}~\cite{zhang2022webuav} &  2023 & 4,500  & 17 & 40 & 710 & 18,841 & 3.30 M   & \cmark  & \xmark  & RGB  & \xmark \\	
                
				\hline
                
	        	\textbf{Anti-UAV318}~\cite{jiang2021anti} &  2021 &  318  & 7 & 28 & 994 & 1,000 & 296.9 K   & \xmark & \xmark  & RGB+TIR  & \xmark  \\	
 
                \textbf{DUT Anti-UAV}~\cite{zhao2022vision} &  2022 & 20  & - & 83 & 1,240 & 2,635  &  24.8 K   & \xmark & \xmark  &  RGB  &  \xmark  \\	

                \textbf{Anti-UAV600}~\cite{zhu2023evidential} &  2023 & 600  & 7 & 28 & 1,158 & 1,500 & 723 K     & \xmark & \xmark  & TIR   & \xmark  \\	
                
                \textbf{Anti-UAV410}~\cite{huang2023anti} &  2024  & 410  & 10 & 28 & 1,069 & 1,500 & 438 K    & \xmark & \xmark &  TIR   & \xmark  \\	
                
                %\textbf{MM-UAV}~\cite{xu2025tri} &  2025 & 1,321  & 7 & 1,509 & 2,129 & 3,558 & 2.8 M   & RGB+TIR+Event & \xmark & \xmark & \cmark & \xmark \\
                
                \textbf{UAV-Anti-UAV}~\cite{zhang2025far} & 2025 &  1,820  & 15  & 14 & 581 &  17,740 & 1.06 M  & \cmark & \xmark  & RGB   & \cmark \\
                
				\hline
				\textbf{U3-RGBT (Ours)}~ & 2026 &  210  & 15  & 149 & 1,343 &  13,336 & 282 K  & \cmark  & \cmark  & RGB+TIR  & \cmark  \\
				\Xhline{0.75pt} % 表格横线加粗
			\end{tabular}
	   }}
\end{table*}

\section{U3-RGBT Dataset}
\label{sec:dataset}

\subsection{Data Collection}

To build a realistic benchmark for unaligned RGBT air-to-air tracking, all video sequences are captured using two representative dual-sensor UAV platforms: the DJI Matrice 30T and the DJI Matrice 4TD (see Fig.~\ref{fig:examples}). Specifically, the DJI Matrice 30T records RGB videos at a resolution of $1920\times1080$ and thermal infrared (TIR) videos at $1280\times1024$, whereas the DJI Matrice 4TD provides higher-resolution RGB footage at $3840\times2160$ while maintaining the same TIR resolution of $1280\times1024$. This heterogeneous sensor configuration introduces substantial cross-modal discrepancies in spatial resolution, field of view, and parallax, naturally yielding unaligned RGBT data that closely mirrors real-world aerial deployment.

As illustrated in Fig.~\ref{fig:examples}, the dataset spans diverse environments and challenging operational conditions. Backgrounds encompass cluttered forests, farmlands, villages, and densely packed buildings. Recordings cover the full diurnal cycle, including daytime, dusk, and night, under varying illumination conditions such as strong glare and severe overexposure, where visual cues often degrade and thermal signatures become critical. In addition, the captured scenes incorporate tiny targets, high-speed maneuvering drones, and multi-UAV distractors. To maximize geometric and kinematic diversity, the observer platform records from multiple viewpoints, including top-down, front-view, side-view, and trailing perspectives, while target UAVs execute complex flight behaviors such as hovering, circling, descending, sharp turning, and rapid acceleration during evasive maneuvers. In total, the collected U3-RGBT dataset comprises 210 paired RGB and TIR video sequences amounting to 282 K frames, with sequence lengths ranging from 149 to 13,336 frames and an average length of 1,343 frames, as summarized in Tab.~\ref{tab:Comp_U3RGBT}.

\subsection{Data Annotation}

All sequences in the U3-RGBT dataset undergo a multi-stage annotation and quality-review process to ensure high precision. Each video is annotated with three complementary types of information to facilitate comprehensive multi-modal research: (1) \textbf{Bounding Boxes:} The target UAV is annotated with an axis-aligned bounding box in every frame, represented as $[x, y, w, h]$, where $(x, y)$ denotes the top-left corner coordinates and $(w, h)$ indicates the width and height of the target, respectively. (2) \textbf{Language Prompts:} We generate concise natural language descriptions for each sequence using the ChatGPT Plus 6.1 Sol model, followed by human verification to ensure accuracy. Each prompt describes the target UAV's category, appearance, motion behavior, and surrounding environment, supporting vision-language tracking under unaligned RGBT conditions. (3) \textbf{Tracking Attributes:} To enable fine-grained performance diagnosis under dual-dynamic and cross-modal challenges, each sequence is annotated with 15 tracking attributes (detailed in subsection~\ref{sec:attributes}).

\subsection{Tracking Attributes} 
\label{sec:attributes}

To facilitate fine-grained performance analysis, every video sequence is annotated with 15 distinct attributes: camera motion (CM), viewpoint changes (VC), partial occlusion (PO), full occlusion (FO), out-of-view (OV), rotation (ROT), similar distractors (SD), illumination variations (IV), motion blur (MB), partial target information (PTI), small object (SO), fast motion (FM), scale variations (SV), aspect ratio variations (ARV), and video length (LEN). Following~\cite{zhang2025cost,zhu2023tiny}, a target is defined as a small object if its mean relative area occupies less than 1\% of the frame while its mean absolute size remains below $\sqrt{22 \times 22}$ pixels.

\section{Experiments}
\label{sec:experiments}

All experiments were executed on a unified Ubuntu 20.04 computing environment equipped with 512 GB of RAM, a 32-core Intel Xeon 8375C processor, and eight NVIDIA RTX 6000 Ada GPUs (48 GB VRAM each), using Python and the PyTorch framework. For a fair comparison, every tracking method was benchmarked on this identical hardware setup, strictly adhering to the original open-source configurations and their officially recommended default hyperparameters.

\subsection{Evaluation Metrics}

Following~\cite{zhang2022webuav,fan2021lasot,huang2019got}, we adopt the one-pass evaluation (OPE) protocol and assess tracker performance across five metrics: precision (Pre), normalized precision (nPre), success rate (AUC), complete success rate (cAUC), and mean accuracy (mACC). All evaluations are computed using the MMOT Evaluation Toolkit\footnote{https://github.com/983632847/Awesome-Multimodal-Object-Tracking}.

\subsection{Evaluated Trackers}

To establish comprehensive baselines for future research, we extensively evaluate 60 state-of-the-art (SOTA) deep trackers across multiple paradigms, including visual-based, vision-language (VL), RGBT-based, RGB-X, and SAM-based tracking frameworks. Note that some trackers may span multiple paradigms. Specifically, the evaluated visual-based trackers are further divided into five architectural categories:

\myPara{CNN-based (8 trackers):} SiamFC~\cite{bertinetto2016fully}, ATOM~\cite{danelljan2019atom}, SiamRPN++~\cite{li2019siamrpn++}, SiamBAN~\cite{ChenZLZJ20}, SiamCAR~\cite{guo2020siamcar}, SiamGAT~\cite{guo2021graph}, AutoMatch~\cite{zhang2021learn}, and TCTrack++~\cite{cao2023towards}.

\myPara{CNN-Transformer-based (6 trackers):} TrDiMP~\cite{wang2021transformer}, TransT~\cite{chen2021transformer}, STARK-ST50~\cite{yan2021learning}, HiFT~\cite{cao2021hift}, ToMP-101~\cite{mayer2022transforming}, and AiATrack~\cite{gao2022aiatrack}.

\myPara{Transformer-based (17 trackers):} SimTrack-B32~\cite{chen2022backbone}, OSTrack~\cite{ye2022joint}, SGLATrack~\cite{xue2025similarity}, GRM~\cite{gao2023generalized}, ZoomTrack~\cite{kou2023zoomtrack}, Aba-ViTrack~\cite{li2023adaptive}, HIPTrack~\cite{cai2024hiptrack}, EVPTrack~\cite{shi2024explicit}, SeqTrack-B256~\cite{chen2023seqtrack}, DropTrack~\cite{wu2023dropmae}, MixFormerV2~\cite{cui2023mixformerv2}, ARTrackV2~\cite{bai2024artrackv2}, ODTrack~\cite{zheng2024odtrack}, LORAT-B224~\cite{lin2024tracking}, ORTrack~\cite{wu2025learning}, ARTrackAC~\cite{Lin_2026_CVPR}, and LETrack~\cite{letrack}.

\myPara{Mamba-based (2 trackers):} MambaNUT~\cite{wu2024mambanut} and MambaTrack~\cite{zhang2025mambatrack}.

\myPara{Mamba-Transformer-based (3 trackers):} MambaLCT~\cite{li2025mambalct}, MCITrack-B224~\cite{kang2025exploring}, and MambaSTS~\cite{zhang2025far}.

Beyond standard visual-only architectures, we also benchmark trackers designed for multi-modal and foundation-model-driven scenarios:

\myPara{Vision-Language (10 trackers):} VLT$_{\rm TT}$~\cite{guo2022divert}, JointNLT~\cite{zhou2023joint}, CiteTracker-256~\cite{li2023citetracker}, All-in-One~\cite{zhang2023all}, UVLTrack~\cite{ma2024unifying}, MambaTrack~\cite{zhang2025mambatrack}, SUTrack-B224~\cite{chen2025sutrack}, DUTrack-256~\cite{li2025dynamic}, ATCTrack~\cite{feng2025atctrack}, and MambaSTS~\cite{zhang2025far}. Note that MambaTrack and MambaSTS also belong to the Mamba-based and Mamba-Transformer-based categories, respectively.

\myPara{RGBT-based (7 trackers):} PMRL~\cite{jin2026progressive}, SFCATrack~\cite{xiao2026unaligned}, AFter~\cite{Lu2025AFTER}, BAT~\cite{cao2024BAT}, CAFormer~\cite{CAFormer}, TBSI~\cite{hui2023bridging}, and UTPTrack-S~\cite{wu2026utptrack}.

\myPara{RGB-X (6 trackers):} ViPT~\cite{ViPT2023cvpr}, SeqTrackV2~\cite{chen2023unified}, UnTrack~\cite{wu2024single}, XTrack~\cite{tan2024xtrack}, SDSTrack~\cite{Hou2024CVPR}, and SEATrack~\cite{su2026seatrack}.

\myPara{SAM-based (3 trackers):} SAM-DA-B~\cite{fu2023sam}, SAM2.1~\cite{ravi2024sam}, and VL-SAM2~\cite{zhang2024towards}. Specifically, SAM-DA-B and SAM2.1 are visual-based trackers, whereas VL-SAM2 is a vision-language tracker.

\begin{figure*}[t]
  \centering
  \includegraphics[width=1.0\linewidth]{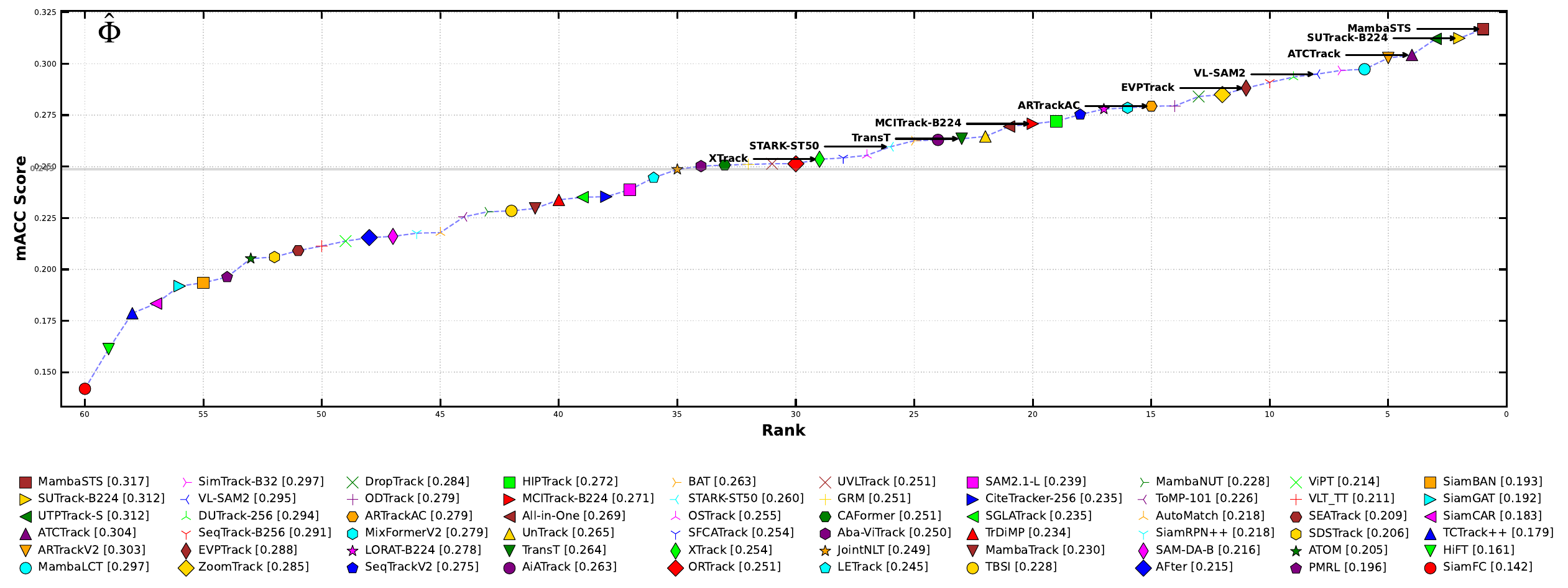}
  \caption{Comparison of mACC scores of 60 SOTA deep trackers on the U3-RGBT dataset. The gray horizontal line indicates the average performance of 60 trackers.}
  \label{fig:macc_ranking}  
\end{figure*}

\subsection{Evaluation Results}

\myPara{Overall Performance.} 
Fig.~\ref{fig:macc_ranking} presents the mACC ranking of all 60 evaluated SOTA deep trackers on the U3-RGBT dataset. Overall, the benchmark remains highly challenging: the mACC scores range from 0.142 (SiamFC~\cite{bertinetto2016fully}) to 0.317 (MambaSTS~\cite{zhang2025far}), with the gray horizontal line indicating an average performance of approximately 0.250 across all 60 trackers. MambaSTS~\cite{zhang2025far} ranks first with an mACC of 0.317, closely followed by SUTrack-B224~\cite{chen2025sutrack} and UTPTrack-S~\cite{wu2026utptrack}, both achieving 0.312, and ATCTrack~\cite{feng2025atctrack} (0.304) and ARTrackV2~\cite{bai2024artrackv2} (0.303). Notably, only these top five trackers surpass the 0.300 threshold. Several other representative methods also achieve competitive performance above the average line, including MambaLCT~\cite{li2025mambalct} (0.297), SimTrack-B32~\cite{chen2022backbone} (0.297), VL-SAM2~\cite{zhang2024towards} (0.295), DUTrack-256~\cite{li2025dynamic} (0.294), and SeqTrack-B256~\cite{chen2023seqtrack} (0.291). In contrast, conventional CNN-based trackers (\eg, SiamFC~\cite{bertinetto2016fully} at 0.142, SiamCAR~\cite{guo2020siamcar} at 0.183, SiamGAT~\cite{guo2021graph} at 0.192, and SiamBAN~\cite{ChenZLZJ20} at 0.193) and early CNN-Transformer frameworks (\eg, HiFT~\cite{cao2021hift} at 0.161) occupy the lower end of the ranking, underscoring the limitations of purely local visual representations under unaligned cross-modal air-to-air tracking conditions. Furthermore, even the top-performing methods exhibit a substantial gap from saturation, indicating significant room for future algorithmic innovation on the U3-RGBT benchmark.

\begin{figure}[ht]
    \centering
    \begin{minipage}{0.48\textwidth}
        \centering
        \includegraphics[width=\textwidth]{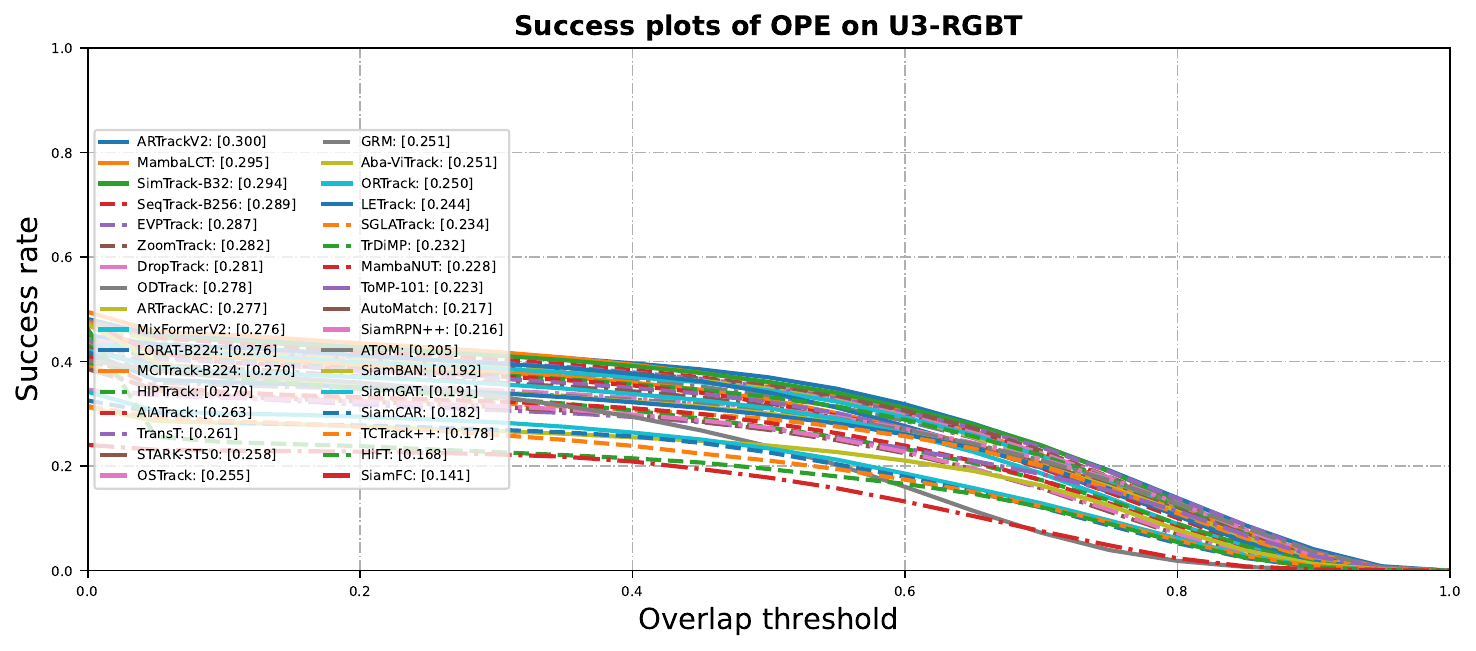}
    \end{minipage}
    \begin{minipage}{0.48\textwidth}
        \centering
        \includegraphics[width=\textwidth]{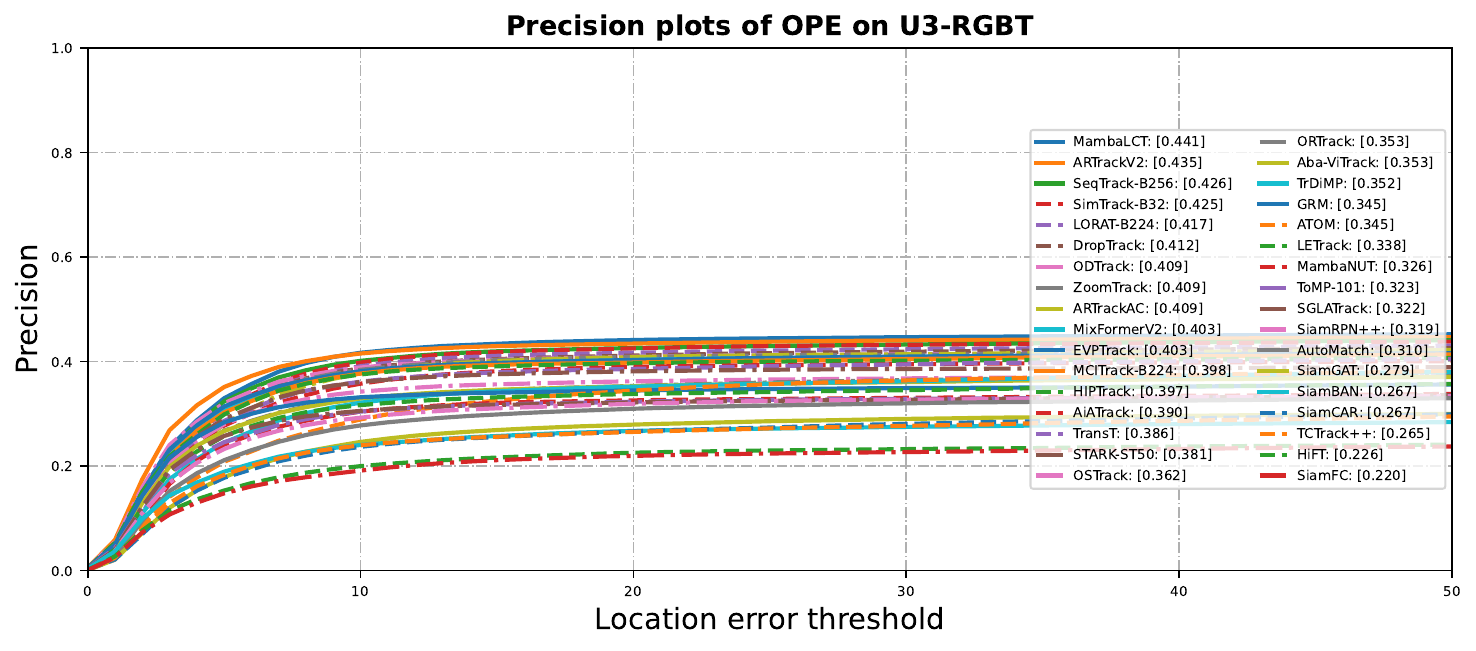}
    \end{minipage}
    \begin{minipage}{0.48\textwidth}
        \centering
        \includegraphics[width=\textwidth]{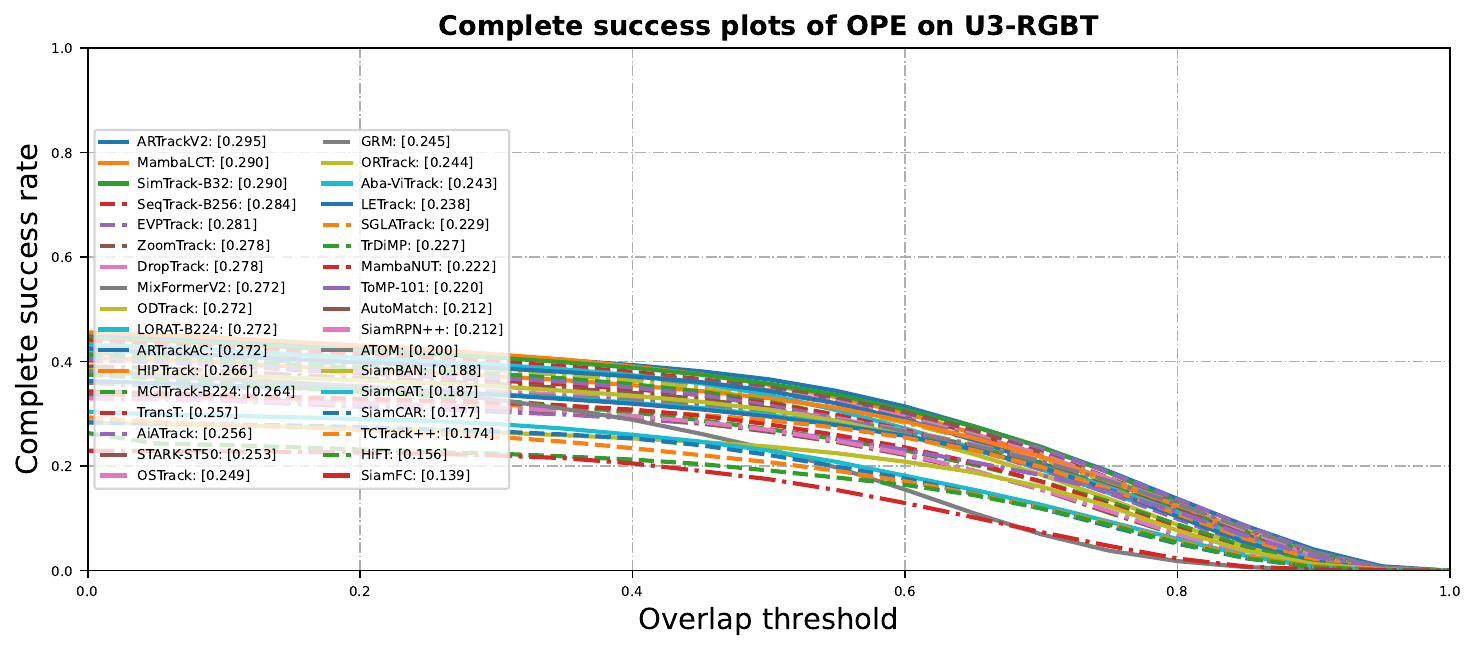}
    \end{minipage}
    \begin{minipage}{0.48\textwidth}
        \centering
        \includegraphics[width=\textwidth]{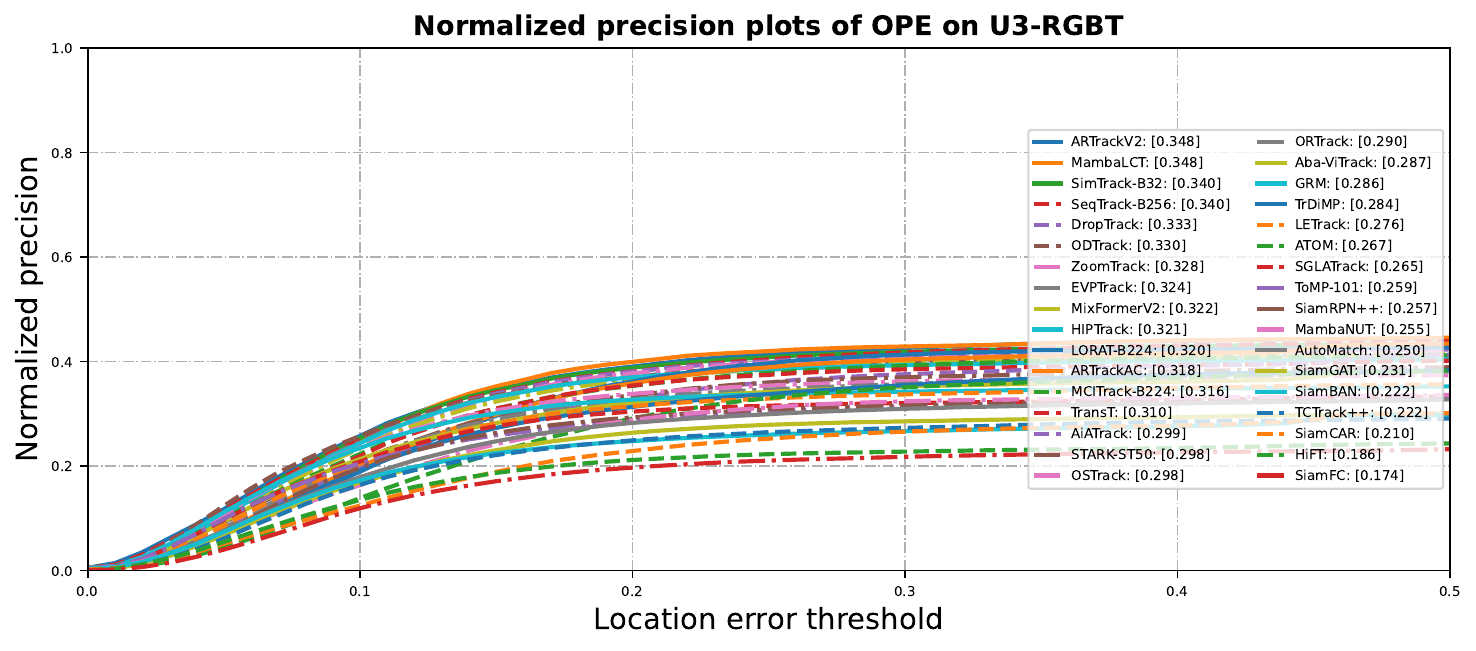}
    \end{minipage}
    
    \caption{Overall performance of visual-based trackers on the U3-RGBT dataset using AUC, Pre, cAUC, and nPre scores.}
    \label{fig:visual}
\end{figure}

\myPara{Results of Visual-based Trackers.} 
Fig.~\ref{fig:visual} compares 34 visual-based trackers on the U3-RGBT dataset across AUC, Pre, cAUC, and nPre. ARTrackV2~\cite{bai2024artrackv2} and MambaLCT~\cite{li2025mambalct} lead the benchmark: ARTrackV2 ranks first in AUC (0.300) and cAUC (0.295) and second in Pre (0.435), whereas MambaLCT tops Pre (0.441) and places second in AUC (0.295) and cAUC (0.290, tied with SimTrack-B32~\cite{chen2022backbone}), with both tying for first in nPre (0.348). They are followed by strong Transformer-based trackers such as SimTrack-B32~\cite{chen2022backbone} (0.294 AUC, 0.425 Pre), SeqTrack-B256~\cite{chen2023seqtrack} (0.289 AUC, 0.426 Pre), and EVPTrack~\cite{shi2024explicit} (0.287 AUC, 0.403 Pre). In contrast, conventional CNN-based trackers (\eg, SiamFC~\cite{bertinetto2016fully} at 0.141 AUC / 0.220 Pre and TCTrack++~\cite{cao2023towards} at 0.178 AUC / 0.265 Pre) and the lightweight CNN-Transformer HiFT~\cite{cao2021hift} (0.168 AUC, 0.226 Pre) trail significantly behind. This clear hierarchy underscores the advantage of global relation modeling and temporal sequence learning over purely local representations for small, misaligned air-to-air targets.

\begin{table}[htbp]
  \centering
  \caption{Comparison of vision-language trackers on the U3-RGBT dataset. We report Pre, AUC, nPre, and cAUC scores. The best results are highlighted in \textbf{bold}.}
  \label{tab:vlt_u3_rgbt}
  \setlength{\tabcolsep}{4.0mm}{
  \begin{tabular}{lcccc}
   \Xhline{0.75pt} % 表格横线加粗
    Method & Pre (\%) & AUC (\%) & nPre (\%) & cAUC (\%) \\
    \hline
    VLT$_{\rm TT}$~\cite{guo2022divert}         & 30.6 & 21.0 & 24.6 & 20.5 \\
    MambaTrack~\cite{zhang2025mambatrack}      & 34.0 & 23.1 & 26.3 & 22.4 \\
    CiteTracker-256~\cite{li2023citetracker} & 32.1 & 23.6 & 26.1 & 22.9 \\
    JointNLT~\cite{zhou2023joint}        & 35.0 & 24.6 & 28.5 & 24.3 \\
    UVLTrack~\cite{ma2024unifying}        & 35.2 & 24.9 & 28.6 & 24.5 \\
    All-in-One~\cite{zhang2023all}      & 38.2 & 26.8 & 31.0 & 26.3 \\
    DUTrack-256~\cite{li2025dynamic}     & 42.2 & 29.2 & 34.2 & 28.6 \\
    ATCTrack~\cite{feng2025atctrack}        & 44.3 & 30.5 & 34.9 & 29.7 \\
    SUTrack-B224~\cite{chen2025sutrack}    & 45.6 & 31.1 & \textbf{36.9} & 30.5 \\
    MambaSTS~\cite{zhang2025far}        & \textbf{46.6} & \textbf{31.3} & \textbf{36.9} & \textbf{31.0} \\
    \Xhline{0.75pt} % 表格横线加粗
  \end{tabular}
  }
\end{table}

\myPara{Results of Vision-Language Trackers.} 
Tab.~\ref{tab:vlt_u3_rgbt} summarizes the performance of 10 vision-language trackers on the U3-RGBT dataset. MambaSTS~\cite{zhang2025far} achieves the best performance across all four metrics, with 46.6\% Pre, 31.3\% AUC, 36.9\% nPre, and 31.0\% cAUC. SUTrack-B224~\cite{chen2025sutrack} ranks second overall, tying with MambaSTS on nPre (36.9\%) while attaining 45.6\% Pre, 31.1\% AUC, and 30.5\% cAUC. They are closely followed by ATCTrack~\cite{feng2025atctrack} (44.3\% Pre, 30.5\% AUC, 34.9\% nPre, 29.7\% cAUC) and DUTrack-256~\cite{li2025dynamic} (42.2\% Pre, 29.2\% AUC, 34.2\% nPre, 28.6\% cAUC). In contrast, earlier vision-language frameworks such as VLT$_{\rm TT}$~\cite{guo2022divert} (30.6\% Pre, 21.0\% AUC, 24.6\% nPre, 20.5\% cAUC), and CiteTracker-256~\cite{li2023citetracker} (32.1\% Pre, 23.6\% AUC, 26.1\% nPre, 22.9\% cAUC) yield substantially lower scores, while JointNLT~\cite{zhou2023joint} (24.6\% AUC), UVLTrack~\cite{ma2024unifying} (24.9\% AUC), and All-in-One~\cite{zhang2023all} (26.8\% AUC) sit in the middle tier. These results demonstrate that recent unified multi-modal architectures and Mamba-Transformer designs more effectively align language prompts with visual dynamics under unaligned RGBT conditions.

\begin{table}[htbp]
  \centering
  \caption{Comparison of RGBT-based trackers on the U3-RGBT dataset.}
  \label{tab:rgbt_u3_rgbt}
  \setlength{\tabcolsep}{4.0mm}{
  \begin{tabular}{lcccc}
    \Xhline{0.75pt} % 表格横线加粗
    Method & Pre (\%) & AUC (\%) & nPre (\%) & cAUC (\%) \\
    \hline
    PMRL$^{\dagger}$~\cite{jin2026progressive}       & 28.0 & 19.5 & 21.6 & 19.0 \\
    AFter~\cite{Lu2025AFTER}      & 31.3 & 21.3 & 25.1 & 21.0 \\
    TBSI~\cite{hui2023bridging}       & 33.0 & 22.6 & 25.9 & 22.2 \\
    CAFormer~\cite{CAFormer}   & 36.9 & 24.9 & 28.9 & 24.4 \\
    SFCATrack~\cite{xiao2026unaligned}  & 38.9 & 25.2 & 30.0 & 24.8 \\
    BAT~\cite{cao2024BAT}        & 37.6 & 26.0 & 30.8 & 25.5 \\
    UTPTrack-S~\cite{wu2026utptrack} & \textbf{44.6} & \textbf{31.1} & \textbf{36.7} & \textbf{30.5} \\
    \Xhline{0.75pt} % 表格横线加粗
    \multicolumn{5}{l}{\footnotesize $^{\dagger}$ Evaluated using our retrained weights, as the official weights are not publicly available.} \\
  \end{tabular}
  }
\end{table}

\myPara{Results of RGBT-based Trackers.} 
Tab.~\ref{tab:rgbt_u3_rgbt} summarizes the evaluation results of 7 RGBT-based trackers on the U3-RGBT dataset, including two methods specifically designed for unaligned RGBT tracking (PMRL~\cite{jin2026progressive} and SFCATrack~\cite{xiao2026unaligned}). UTPTrack-S~\cite{wu2026utptrack} achieves the best performance across all four metrics, with 44.6\% Pre, 31.1\% AUC, 36.7\% nPre, and 30.5\% cAUC, outperforming the second-best methods by substantial margins. BAT~\cite{cao2024BAT} ranks second in AUC (26.0\%), nPre (30.8\%), and cAUC (25.5\%) while achieving 37.6\% Pre, whereas the unaligned tracker SFCATrack~\cite{xiao2026unaligned} obtains the second-highest Pre score (38.9\%) along with 25.2\% AUC, 30.0\% nPre, and 24.8\% cAUC. CAFormer~\cite{CAFormer} sits in the middle tier with 36.9\% Pre, 24.9\% AUC, 28.9\% nPre, and 24.4\% cAUC. In contrast, TBSI~\cite{hui2023bridging} (33.0\% Pre, 22.6\% AUC, 25.9\% nPre, 22.2\% cAUC) and AFter~\cite{Lu2025AFTER} (31.3\% Pre, 21.3\% AUC, 25.1\% nPre, 21.0\% cAUC) exhibit notably lower accuracy. Surprisingly, another unaligned RGBT tracker, PMRL~\cite{jin2026progressive}, records the lowest performance (28.0\% Pre, 19.5\% AUC, 21.6\% nPre, and 19.0\% cAUC). These results indicate that not only do conventional aligned-assumption RGBT trackers struggle on U3-RGBT, but even existing unaligned RGBT methods fail to effectively handle the extreme dynamic parallax, drastic resolution discrepancies, and tiny high-speed targets in real-world air-to-air interception, highlighting the urgent need for more robust cross-modal alignment mechanisms.

\begin{table}[htbp]
  \centering
  \caption{Comparison of RGB-X trackers on the U3-RGBT dataset.}
  \label{tab:rgbx_u3_rgbt}
  \setlength{\tabcolsep}{4.0mm}{
  \begin{tabular}{lcccc}
    \Xhline{0.75pt} % 表格横线加粗
    Method & Pre (\%) & AUC (\%) & nPre (\%) & cAUC (\%) \\
    \hline
    SDSTrack~\cite{Hou2024CVPR}   & 28.9 & 20.5 & 24.0 & 20.0 \\
    SEATrack~\cite{su2026seatrack}   & 29.9 & 20.8 & 24.1 & 20.3 \\
    ViPT~\cite{ViPT2023cvpr}       & 30.5 & 21.4 & 24.8 & 20.7 \\
    XTrack~\cite{tan2024xtrack}     & 35.6 & 25.1 & 29.4 & 24.8 \\
    UnTrack~\cite{wu2024single}    & 37.6 & 26.3 & 30.4 & 25.7 \\
    SeqTrackV2~\cite{chen2023unified} & \textbf{39.1} & \textbf{27.3} & \textbf{32.6} & \textbf{26.8} \\
    \Xhline{0.75pt} % 表格横线加粗
  \end{tabular}
  }
\end{table}

\myPara{Results of RGB-X Trackers.} 
Tab.~\ref{tab:rgbx_u3_rgbt} presents the results of 6 SOTA RGB-X trackers on the U3-RGBT dataset. SeqTrackV2~\cite{chen2023unified} achieves the best performance across all four metrics, with 39.1\% Pre, 27.3\% AUC, 32.6\% nPre, and 26.8\% cAUC. UnTrack~\cite{wu2024single} ranks second across all metrics (37.6\% Pre, 26.3\% AUC, 30.4\% nPre, 25.7\% cAUC), followed by XTrack~\cite{tan2024xtrack} (35.6\% Pre, 25.1\% AUC, 29.4\% nPre, 24.8\% cAUC). In contrast, ViPT~\cite{ViPT2023cvpr} (30.5\% Pre, 21.4\% AUC, 24.8\% nPre, 20.7\% cAUC), SEATrack~\cite{su2026seatrack} (29.9\% Pre, 20.8\% AUC, 24.1\% nPre, 20.3\% cAUC), and SDSTrack~\cite{Hou2024CVPR} (28.9\% Pre, 20.5\% AUC, 24.0\% nPre, 20.0\% cAUC) exhibit noticeably lower accuracy. These results suggest that general-purpose RGB-X trackers still face significant challenges in adapting to the unaligned RGBT modalities and small air-to-air targets in U3-RGBT.

\begin{table}[htbp]
  \centering
  \caption{Comparison of SAM-based trackers on the U3-RGBT dataset.}
  \label{tab:sam_u3_rgbt}
  \setlength{\tabcolsep}{4.0mm}{
  \begin{tabular}{lcccc}
    \Xhline{0.75pt} % 表格横线加粗
    Method & Pre (\%) & AUC (\%) & nPre (\%) & cAUC (\%) \\
    \hline
    SAM-DA-B~\cite{fu2023sam}   & 29.4 & 21.4 & 24.4 & 21.0 \\
    SAM2.1-B~\cite{ravi2024sam}   & 44.1 & 22.4 & 39.9 & 21.4 \\
    SAM2.1-L~\cite{ravi2024sam}   & 46.2 & 24.1 & 42.1 & 23.2 \\
    VL-SAM2~\cite{zhang2024towards}    & \textbf{51.7} & \textbf{29.1} & \textbf{46.2} & \textbf{28.7} \\
    \Xhline{0.75pt} % 表格横线加粗
  \end{tabular}
  }
\end{table}

\myPara{Results of SAM-based Trackers.} 
Tab.~\ref{tab:sam_u3_rgbt} summarizes the evaluation results of 4 SAM-based trackers on the U3-RGBT dataset. VL-SAM2~\cite{zhang2024towards} achieves the best performance across all four metrics, with 51.7\% Pre, 29.1\% AUC, 46.2\% nPre, and 28.7\% cAUC. SAM2.1-L~\cite{ravi2024sam} ranks second (46.2\% Pre, 24.1\% AUC, 42.1\% nPre, 23.2\% cAUC), followed by SAM2.1-B~\cite{ravi2024sam} (44.1\% Pre, 22.4\% AUC, 39.9\% nPre, 21.4\% cAUC), whereas SAM-DA-B~\cite{fu2023sam} lags significantly behind (29.4\% Pre, 21.4\% AUC, 24.4\% nPre, 21.0\% cAUC). Notably, VL-SAM2~\cite{zhang2024towards} surpasses the top-performing vision-language tracker MambaSTS~\cite{zhang2025far} in localization precision, achieving 51.7\% vs. 46.6\% in Pre and 46.2\% vs. 36.9\% in nPre. This advantage can be attributed to its foundation-model-driven segmentation backbone combined with vision-language prompting, which enables more accurate target center localization and boundary delineation for small, unaligned air-to-air targets, even though its overall overlap scores (29.1\% AUC and 28.7\% cAUC) remain lower than those of MambaSTS (31.3\% AUC and 31.0\% cAUC).

\section{Conclusion}
\label{sec:conclusion}

In this paper, we introduce U3-RGBT, a benchmark dedicated to unaligned RGBT air-to-air Anti-UAV tracking. Consisting of 210 paired RGB-TIR sequences (282\,K frames) captured without manual pre-alignment, it is annotated with bounding boxes, verified language prompts, and 15 tracking attributes. Extensive evaluations of 60 trackers across multiple paradigms reveal severe performance bottlenecks under dual-dynamic motion and cross-modal misalignment, highlighting substantial room for future research in practical low-altitude security systems. In the future, we plan to expand the dataset scale, broaden scenario coverage, and incorporate a wider variety of UAV categories.

%%%%%%%%%%%%%%%%%%%%%%%%%%%%%%%%%%%%%%%%%%%%%%%%%%%%%%%%%%%%

%%%%%%%%% REFERENCES
{
\small 
\bibliography{reference}
\bibliographystyle{plain}
}

\end{document}